\documentclass[10pt,letterpaper]{article}

\usepackage[letterpaper,margin=1.08in,includefoot]{geometry}
\usepackage[T1]{fontenc}
\usepackage[utf8]{inputenc}
\usepackage{lmodern}
\usepackage{microtype}
\usepackage{graphicx}
\usepackage{booktabs}
\usepackage{tabularx}
\usepackage{amsmath,amssymb}
\usepackage{caption}
\usepackage{xcolor}
\usepackage[authoryear,round]{natbib}
\usepackage[hyphens]{url}
\usepackage[colorlinks=true,linkcolor=blue!55!black,citecolor=blue!55!black,urlcolor=blue!55!black]{hyperref}

\hypersetup{
  pdfauthor={Xuji Zhang},
  pdftitle={StateKV: Visibility-Aware KV Cache Management for Vision-Language-Action Policies}
}

\title{\textbf{StateKV: Visibility-Aware KV Cache Management\\for Vision-Language-Action Policies}}
\author{Xuji Zhang\\
\texttt{zhangxuji@mail.ustc.edu.cn}}
\date{}

\begin{document}
\maketitle

\begin{abstract}
We study bounded visual memory for history-dependent Vision-Language-Action (VLA) manipulation in simulation on RoboMME. On RoboMME, the released uniform frame-sampling baseline (FrameSamp+Modul) retained a relevant evidence frame in 356 of 388 test failures outside InsertPeg, yet still chose the wrong object in 277 of 278 validation failures across eight selection tasks and dropped from 65.7\% to 20.6\% under a 300-step static wait. We propose StateKV, a visibility-aware key-value (KV) cache manager that bounds the active memory payload exposed to the policy reader. StateKV stores pre-occlusion visual keys and values by image grid cell in a spatial state table, updates entries online under occlusion, cover motion, and reappearance, and records arm motion in a separate change-triggered event log read through the standard modulator. Base-camera patches attend to their spatially indexed table entries through zero-initialized rank-16 adapters trained end-to-end on action loss alone. At 512 active slots on RoboMME, StateKV solved 455 of 800 test episodes (56.9\%) versus 364 (45.5\%) for the locally evaluated FrameSamp+Modul checkpoint (+11.4 points, 95\% CI [7.9, 14.9]), and reached 55.4\% with 128 slots compared with 44.5\% published for 512-slot FrameSamp+Modul. Improvements are largest on object permanence (+59.0 points, 83.5\% vs.\ 24.5\%) and visual reference (+9.0 points), while across seven test tasks with a 300-step static wait, StateKV maintained 65.7\% accuracy versus 22.6\% for FrameSamp+Modul.
\end{abstract}

\begin{figure}[t]
\centering
\includegraphics[width=\textwidth]{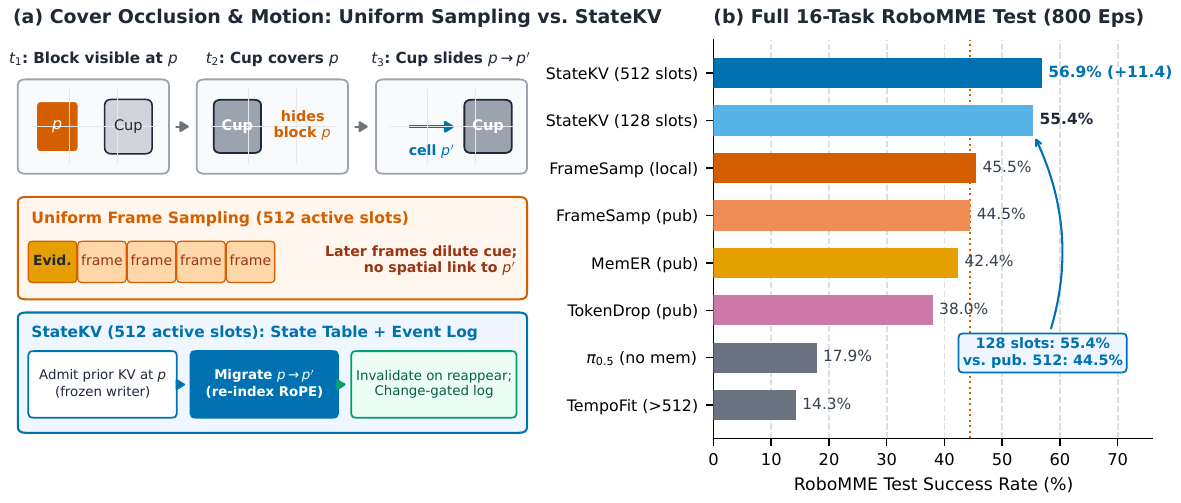}
\caption{\textbf{(a)} Conceptual illustration of a cover occluding and moving over a target block across a tabletop. Uniform frame sampling fills active slots with subsequent frames that dilute earlier cues and carry no spatial link to the cover's new cell $p'$, whereas StateKV admits pre-occlusion patch KV pairs at $p$, migrates them to $p'$ by rotary re-indexing, invalidates entries upon reappearance, and gates event logging on scene change. Static waits and cover swaps are evaluated in separate task sets. \textbf{(b)} Full 16-task RoboMME test accuracy (800 episodes). Published scores follow RoboMME's multi-seed aggregation; local checkpoints share identical test episodes. StateKV reaches 56.9\% at 512 slots (+11.4 paired points over local FrameSamp+Modul) and 55.4\% at 128 slots (versus 44.5\% published for 512-slot FrameSamp+Modul).}
\label{fig:teaser}
\end{figure}

\section{Introduction}
\label{sec:intro}

Vision-Language-Action (VLA) models map visual observations and language instructions directly to continuous robot controls \citep{pi05,moh,scale}. History-dependent manipulation introduces partial observability, because cues such as an object hidden under a cup, a brief visual highlight, or a prior action count often vanish before the policy acts \citep{robomme,soma,sam2act}. During closed-loop rollouts, feeding every past visual token into self-attention grows active context with episode length, motivating bounded-memory interfaces that cap the tokens exposed to the policy at each step. On RoboMME \citep{robomme}, however, published memory-augmented $\pi_{0.5}$ baselines remain well below human performance (44.5\% vs.\ 90.5\%), and doubling the published FrameSamp+Modul budget from 512 to 1,024 active slots yields only +1.4 percentage points.

A recurring challenge in bounded visual memory is update pressure between evidence appearance and decision time, studied for delayed queries in streaming video by \citet{protokv}. In robotic manipulation, this gap is compounded by physical occlusion and object displacement, where hundreds of steps, arm motions, cover swaps, or idle pauses can separate an early cue from the final grasp \citep{robomme,clock}. A policy may retain a view of a target and still reach for the wrong object after a swap. Diagnosing RoboMME's released FrameSamp+Modul checkpoint shows that its failures seldom arise from dropping the evidence frame. Across 800 test episodes, 356 of 388 failures outside InsertPeg occurred while a relevant frame remained in memory (only 11 lacked one). In a separate validation analysis of eight object-selection tasks, the same checkpoint succeeded in 30.5\% of episodes and selected a wrong candidate in 277 of 278 failures. Inserting a 300-step static pause after the evidence appeared reduced seven-task validation accuracy from 65.7\% to 20.6\%, near memory-free $\pi_{0.5}$ (23.4\%), even though every annotated evidence event still retained a frame in the buffer.

Existing memory designs for VLA policies explore several trade-offs. Perceptual history methods such as FrameSamp+Modul \citep{robomme}, TempoFit \citep{tempofit}, and StreamPI \citep{streampi} bound the active policy input through sampled frames or sliding KV windows, whereas architectures such as MemoryVLA \citep{memoryvla}, MemER \citep{memer}, and HiMe \citep{hime} maintain perceptual-cognitive feature stores, retrieved past observations, or hierarchical planners outside standard single-pass self-attention. Here, we target a bounded active slot budget where stored visual state is indexed by image location and read directly by standard VLM self-attention without external multi-pass retrieval.

Recent work on streaming visual KV caching \citep{protokv,decouplecache,contextforcing} and KV eviction \citep{kvp,count} highlights that cache value depends on future utility, while \citet{quest} shows that token relevance varies dynamically with the current query. In tabletop manipulation, physical visibility provides a geometric proxy for retention value, which we refer to as \emph{physical re-observability}. Regions that stay visible at their grid location need no cache slot because the live camera already provides them. When a cover occludes a target, the target's prior appearance can no longer be observed directly and warrants caching; when the cover translates, updating the stored entry's spatial address keeps it aligned with the cover; and when the target reappears, invalidating the cached entry reclaims capacity.

We propose StateKV, a visibility-aware KV cache manager operating within a fixed active budget (default 512 slots, Figure~\ref{fig:teaser}a). StateKV combines two online stores, namely a spatially addressed \emph{state table} holding native layer-wise pre-RoPE VLM keys and values for occluded base-camera patches alongside compact interaction row headers, and a change-triggered \emph{event log} tracking arm motion and scene transitions through the standard modulator interface. Seven deterministic cache operations handle arm masking, stability-gated admission, reappearance invalidation, elsewhere-visibility tiering, priority eviction, budget allocation, and local cover migration. At readout, each base-camera patch attends to its spatially indexed table row via zero-initialized rank-16 adapters and rotary re-indexing, trained end-to-end on $\pi_{0.5}$ using action loss alone. We evaluate StateKV in simulation across all 16 RoboMME tasks. On RoboMME test episodes at 512 active slots (Figure~\ref{fig:teaser}b), StateKV solved 455 of 800 episodes (56.9\%) versus 364 (45.5\%) for the locally paired FrameSamp+Modul checkpoint (+11.4 points, 95\% CI [7.9, 14.9]), and reached 55.4\% using 128 slots compared with 44.5\% published for 512-slot FrameSamp+Modul.

\paragraph{Contributions.}
(1) We diagnose the released FrameSamp+Modul baseline on RoboMME, separating evidence retention from wrong-object selection, static-delay degradation, and weak slot-level attention selectivity.
(2) We introduce StateKV, pairing a spatially addressed pre-RoPE native-KV state table with a change-triggered event log managed by seven visibility-based rules under a bounded active slot budget, trained end-to-end on action loss alone.
(3) We validate StateKV across all 16 RoboMME tasks, including budget scaling from 64 to 1,024 slots, fixed-trajectory replay, same-GPU component ablations, temporal perturbations, attention probing, and single-GPU A100 runtime profiling.

\section{Problem Setup and Empirical Diagnosis}
\label{sec:analysis}

Before describing StateKV, we formalize the bounded active-memory inference setting and examine why the released FrameSamp+Modul baseline \citep{robomme} fails on 436 of 800 RoboMME test episodes despite maintaining a historical buffer of up to 32 sampled frames.

\subsection{Bounded-Memory VLA Inference and Evidence Definition}
\label{sec:setup_diag}

We consider closed-loop manipulation with a Transformer-based VLA policy ($\pi_{0.5}$, \citealp{pi05}), where an 18-layer vision-language backbone encodes language instructions and current RGB camera frames into a token prefix read by a flow-matching action expert. Execution spans up to 1,300 control steps (and longer observation streams when tasks include an initial demonstration segment), so appending every past visual token directly to self-attention scales active memory and attention cost linearly with stream length \citep{robomme,protokv}.

We evaluate bounded-memory inference under three constraints aligned with RoboMME's perceptual memory protocol. First, the active memory payload exposed to the policy reader is capped at a fixed slot budget $B$ (default $B=512$ active tokens, with comparable bfloat16 active feature-payload comparisons). Second, memory updates run online without future query knowledge, so retention cannot depend on upcoming subgoals. Third, the policy consumes active memory directly during closed-loop inference without multi-pass retrieval over external episodes.

\begin{figure}[t]
\centering
\includegraphics[width=\textwidth]{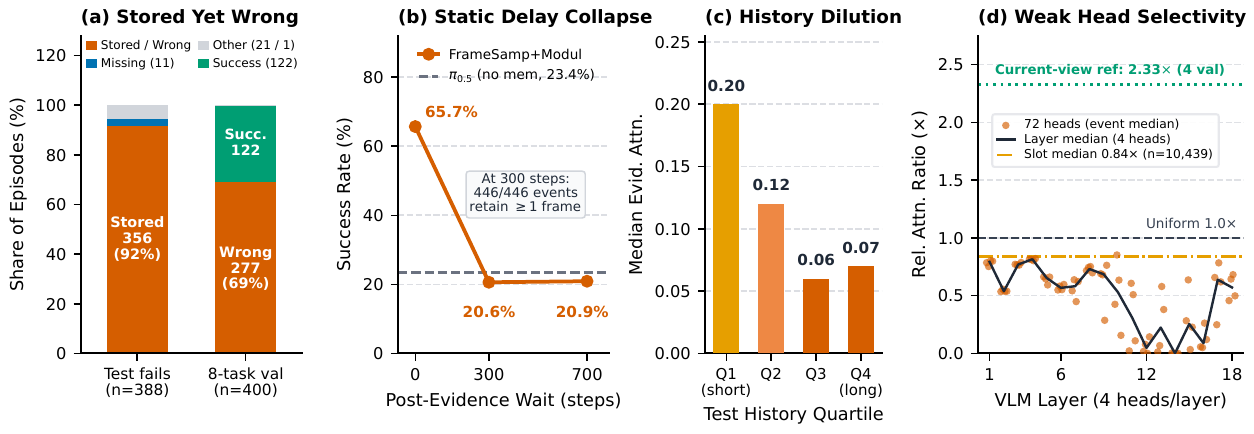}
\caption{Empirical diagnosis of released FrameSamp+Modul on RoboMME. \textbf{(a)} Failure decomposition on 388 non-InsertPeg test failures (left) and 400 eight-task validation object-choice episodes (right) shows that failures rarely lack an evidence frame in memory (11/388), while wrong-object selections account for 277 of 278 validation failures. \textbf{(b)} Post-evidence static pauses across seven validation tasks drop accuracy near memory-free $\pi_{0.5}$ (23.4\%), even though at 300 steps all 446 annotated evidence events retain at least one frame. \textbf{(c)} Median evidence attention mass is lower in the two longer-history quartiles on test episodes. \textbf{(d)} Test attention ratios comparing per-event medians for all 72 heads (points, black layer-median curve, 0/72 heads $>1.0\times$) against the pooled evidence-slot median ($0.84\times$ $[0.81, 0.87]$ over $n=10{,}439$ slots) and a separate four-task validation reference where memory-free $\pi_{0.5}$ attends to visible targets in the current frame ($2.33\times$).}
\label{fig:diagnosis}
\end{figure}

To examine how uniform frame sampling behaves under these constraints, we inspect the released FrameSamp+Modul checkpoint, which uniformly samples up to 32 historical frames and pools each into 16 tokens (up to 512 active slots fed into the action-expert modulator). For post-hoc diagnosis only, and never exposed to any policy, we annotate each episode's \emph{evidence window} from simulator event logs (such as the final visible frames of a block before a cup covers it, or the frames showing a visual highlight). Figure~\ref{fig:diagnosis} summarizes our observations.

\subsection{Failures Rarely Lack Evidence Frames}
\label{sec:diag_obs1}

We first checked whether the relevant frame was still in memory at the time of an error on the released FrameSamp+Modul checkpoint. Across 800 test episodes, the released checkpoint failed on 436 episodes (45.5\% local test accuracy, compared with 44.5\% published across multi-seed aggregation in \citealp{robomme}). Separating InsertPeg (48 failures dominated by fine geometric insertion, while retaining it in all aggregate accuracy metrics), only 11 of the remaining 388 failures (2.8\%) lacked an evidence frame in the buffer at the first erroneous commitment, whereas 356 failures (91.8\%) occurred while a relevant frame remained stored, and 21 (5.4\%) fell outside either category (Figure~\ref{fig:diagnosis}a, left).

In a separate validation analysis across the eight permanence and reference tasks that require choosing among three or four candidate objects (400 episodes), the same released checkpoint succeeded in 122 episodes (30.5\%) and selected a wrong candidate in 277 of its 278 failures, with 1 episode not reaching a decision (Figure~\ref{fig:diagnosis}a, right). Keeping a historical frame inside a flat temporal buffer is therefore insufficient on its own when targets are subsequently occluded or relocated.

\subsection{Update Pressure under Waits and Weak Attention Selectivity}
\label{sec:diag_obs2}

Two additional measurements clarify why stored frames do not prevent selection errors.

\paragraph{Static pauses degrade uniform frame sampling.}
Uniform frame sampling distributes slots across elapsed timesteps instead of scene changes. Between an evidence event at $t_e$ and action time $t_q$, intervening observations shift the relative indices of earlier samples and compete for the same 32-frame capacity \citep{protokv}. To isolate elapsed time from scene complexity, we held the robot stationary for 300 or 700 steps after evidence appearance across seven validation tasks (350 episodes per condition). FrameSamp+Modul dropped from 65.7\% at 0 delay to 20.6\% at 300 steps and 20.9\% at 700 steps, near memory-free $\pi_{0.5}$ (23.4\%), even though at 300 steps all 446 annotated evidence events spanning the wait still retained at least one frame in the buffer (and 376 of 386 events did so at 700 steps; Figure~\ref{fig:diagnosis}b). On unperturbed test episodes, median attention mass on evidence frames was also lower in the two longer-history quartiles (0.20, 0.12, 0.06, and 0.07 across length quartiles; Figure~\ref{fig:diagnosis}c). This sensitivity to idle frames is consistent with the temporal-shortcut hypothesis analyzed by \citet{clock}.

\paragraph{Slot-level memory readout shows weak selectivity.}
To measure whether attention concentrates on evidence tokens in the temporal buffer, we compute the relative attention ratio on each evidence slot versus a uniform distribution over visible memory slots, averaging across layers and heads. Across the 10,439 evidence slots on test episodes, the pooled median ratio is $0.84\times$ $[0.81, 0.87]$ (2,000 episode-clustered bootstrap resamples; averaging within each of the 2,272 hit events before taking the median gives $0.792\times$). Evaluating each head separately over events shows that 0 of 72 heads exceed a median ratio of $1.0\times$ (Figure~\ref{fig:diagnosis}d). Early layers attend mainly to initial slots while late layers attend mainly to recent slots. Under 300- and 700-step validation waits, where competing slots hold nearly identical static frames, task-averaged ratios rise to $1.29\times$ and $1.65\times$ (from $0.79\times$ at 0 wait). As a separate reference, when memory-free $\pi_{0.5}$ attends to visible target patches in the current frame across four validation tasks, the target-attention ratio is $2.33\times$.

\paragraph{Design implications.}
While attention ratios alone do not establish causality, these observations point to three design priorities for bounded VLA memory. First, occluded appearances should be indexed by workspace location so historical features align with current candidates after cover motion. Second, temporal logging should advance on scene change instead of wall-clock steps so static pauses do not overwrite or shift history. Third, active capacity should prioritize regions that are no longer visible in the live frame. These principles motivate StateKV.

\section{Method: StateKV}
\label{sec:method}

We introduce StateKV, a visibility-aware KV cache manager that bounds the active memory payload exposed to a VLA policy under occlusion, cover translation, and intervening motion. When a cup covers a block and slides across a tabletop, two physical transitions occur. First, the block disappears behind the cup, making its stable appearance prior to occlusion the informative state. Second, the cup moves to a new location, shifting where that hidden block resides while leaving the hidden appearance unchanged. Uniform frame sampling records both transitions alongside idle frames as a function of elapsed time.

\begin{figure}[t]
\centering
\includegraphics[width=\textwidth]{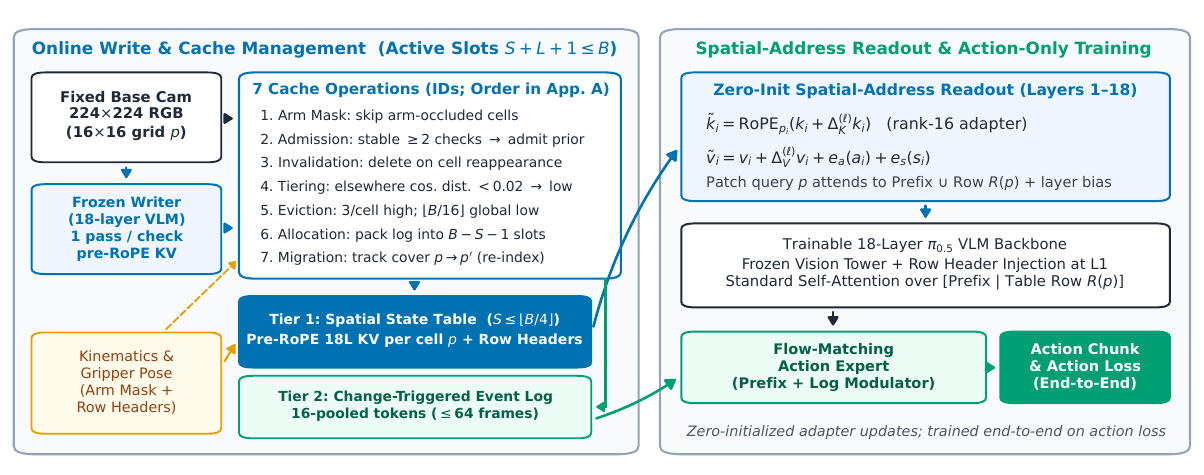}
\caption{Architecture of StateKV on $\pi_{0.5}$. \textbf{Left:} A frozen 18-layer VLM writer encodes each checked base-camera frame once into pre-RoPE KV pairs; seven cache operations (numbered by identifier; execution order detailed in Appendix~\ref{app:impl}) maintain the spatial state table and change-triggered event log under the active reader slot cap $S+L+1 \le B$. \textbf{Right:} Across all 18 trainable VLM layers, each base-camera patch query attends jointly to the standard multimodal prefix and its spatially indexed table row $R(p)$ via zero-initialized rank-16 adapters and rotary re-indexing $\mathrm{RoPE}_{p_i}$, while the flow-matching action expert consumes the event log and trains end-to-end on action loss.}
\label{fig:method}
\end{figure}

StateKV meets the three active-memory constraints of Section~\ref{sec:setup_diag} by capping the active slots exposed to the policy reader, updating memory online without future query knowledge, and exposing stored KV pairs directly to standard $\pi_{0.5}$ self-attention. Within the shared active slot budget (default $B=512$), StateKV maintains two complementary stores (Figure~\ref{fig:method}). Tier~1 is a spatially addressed \emph{state table} storing native pre-RoPE VLM KV entries for occluded base-camera patches together with compact row headers. Tier~2 is a change-triggered \emph{event log} recording arm-driven transitions in change-counter space through the action-expert modulator.

At inference, each base-camera patch attends jointly to the standard VLM prefix and the active table entries addressed to its grid cell through zero-initialized adapters, while the action expert reads the event log through the modulator interface. Every four frames, the manager tracks moving covers, reclaims entries whose appearances reappear, and packs the event log into the remaining active slots.

\subsection{Two-Tier Memory Representation and Active Budget}
\label{sec:stores}

We instantiate StateKV on $\pi_{0.5}$ \citep{pi05}, whose 18-layer VLM backbone resizes each RGB observation to $224\times 224$ and tokenizes it into a $16\times 16$ grid of $14\times 14$ patches. The spatial state table indexes the 256 cells $p \in \{1,\dots,256\}$ of the fixed base camera; the wrist camera moves continuously with the end-effector and is not spatially indexed.

\paragraph{Active slot and byte payload bounds.}
Let $S$ denote the number of active state-table entries, $L$ the number of active event-log tokens, and $B$ the active slot budget (default $B=512$). All 256 per-cell row headers collectively count as one budget slot. Every bounded configuration enforces
\begin{equation}
  S + L + 1 \le B, \qquad S \le \lfloor B/4 \rfloor,
  \label{eq:budget}
\end{equation}
which limits active table entries to $S \le 128$ when $B=512$ and implies $L \le B - 1 - S$ (so $L \le 383$ at maximum $S=128$, while smaller $S$ permits larger $L$). The budget limits active inputs to the reader. The implementation also retains frame history and reference metadata inside the manager to support log frame selection and change tracking (Appendix~\ref{app:budget}). In bfloat16, each 18-layer KV table entry stores $18 \times 2 \times 256$ scalars ($18$\,KiB), each pooled event-log token stores $2{,}048$ scalars ($4$\,KiB), and all 256 two-byte row headers take $512$\,B ($<1$\,KiB). Hence the active feature payload satisfies
\begin{equation}
  18S + 4L + 1 \le 4B - 3 + 14\lfloor B/4 \rfloor\ \text{KiB},
  \label{eq:bytes}
\end{equation}
giving upper bounds of $3{,}837$\,KiB ($\le 3.75$\,MiB) at $B=512$ and $1{,}917$\,KiB ($\le 1.9$\,MiB) at $B=256$, compared with $2$\,MiB for 512 and $4$\,MiB for 1,024 uniform FrameSamp feature tokens (excluding addressing indices, attention masks, manager history, model weights, and temporary tensors). Section~\ref{sec:system} therefore reports both slot-matched comparisons and active feature payload comparisons at comparable byte budgets.

\paragraph{Spatially addressed pre-RoPE KV state table.}
For each unmasked base-camera cell $p$, the manager maintains a current reference appearance. A frozen copy of the base $\pi_{0.5}$ VLM (the \emph{frozen writer}, following encoder-reader decoupling in \citealp{longmem}) encodes each checked frame once, and changed cells update their references. Whenever a stable reference disappears from cell $p$, its prior appearance is admitted into table row $p$ as native VLM keys and values across all 18 layers. Inspired by separating KV construction from positional encoding \citep{decouplecache}, we store keys prior to applying rotary positional encoding (pre-RoPE) and apply the rotary transform at the entry's current cell when reading a stored key. Although upper-layer features can still carry indirect spatial context, re-applying $\mathrm{RoPE}_{p'}$ lets an entry migrate from cell $p$ to $p'$ under a moving cover without re-encoding the historical image. Each cell $p$ also holds a two-integer \emph{row header} recording (i) the cumulative count of gripper open/close transitions projected onto cell $p$ and (ii) the episode-wide ordinal rank of the first gripper transition at cell $p$, derived from robot kinematics and calibrated camera projection.

\paragraph{Change-triggered event log.}
Because the state table masks out the robot arm to preserve clean tabletop state, counting and trajectory-imitation tasks still need a record of arm motion. Our \emph{event log} keeps the 16-pooled-token per-frame format and action-expert modulator interface of FrameSamp+Modul \citep{robomme}, but indexes history by scene change instead of wall-clock time. An event counter increments at a check only when any base-camera cell (including the arm) changes relative to the log reference, so static pauses leave the counter unchanged. Historical checks are sampled uniformly in change-counter space (excluding the current live frame), with temporal embeddings encoding elapsed change-steps. A pooled token is marked redundant if all 16 patches in its $4\times 4$ block differ by $<0.08$ mean absolute RGB from the next sampled frame (or the live frame for the newest sample). When space is tight, redundant tokens are dropped first, starting with the oldest; when space permits, redundant tokens remain, and if active slots still overflow, non-redundant tokens are dropped oldest-first. Across fixed-trajectory replay decision points, this packing selects an average of 17.3 distinct historical frames at $B=64$ and 49.5 frames at $B=512$ (up to a 64-frame cap), compared with 4 and 32 frames under uniform sampling.

\subsection{Online Cache Management by Physical Re-Observability}
\label{sec:manager}

Every four environment frames during demonstration replay and closed-loop rollout, the manager evaluates physical visibility along three replacement-cost tiers. Regions currently \emph{visible at cell $p$} incur zero replacement cost because the live frame already supplies them. Appearances \emph{visible elsewhere at $p'\neq p$} incur low replacement cost because the displaced object remains observable on the tabletop and can be evicted early if capacity is needed. Appearances that are \emph{occluded or disappeared} carry high replacement cost because they cannot be read from the live view and must follow their occluder when it moves.

To capture local geometric changes while tolerating lighting shifts across the table, same-cell change detection uses mean absolute RGB difference on $[-1,1]$ (threshold $\ge 0.167$, exact value $0.16704$), whereas cross-cell matching compares visual patch features via cosine distance ($<0.02$). Table~\ref{tab:ops} lists the seven deterministic cache operations; numbers identify operations, while Appendix~\ref{app:impl} specifies their exact six-stage execution order (propagating active cover tracks first, followed by invalidation, admission, tiering, eviction, and log allocation).

\begin{table}[t]
\caption{Seven deterministic online cache-management operations governed by physical re-observability (default $B=512$; caps scale proportionally with $B$). Numbers identify operations; Appendix~\ref{app:impl} gives the six-stage execution order and exact thresholds.}
\label{tab:ops}
\centering\small
\begin{tabularx}{\linewidth}{@{}l>{\raggedright\arraybackslash}X@{}}
\toprule
Operation & Online update rule \\
\midrule
\textbf{1. Arm mask} & Project robot arm kinematics onto the $16\times 16$ grid and skip table checks and writes on arm-occluded cells. \\
\addlinespace[2pt]
\textbf{2. Admission} & When an unmasked cell changes ($\Delta_{\text{RGB}}\ge 0.167$), admit its prior reference if stable for $\ge 2$ visible checks and update the reference to the live view. \\
\addlinespace[2pt]
\textbf{3. Invalidation} & Delete any table entry in row $p$ whose stored appearance reappears at cell $p$ ($\Delta_{\text{RGB}} < 0.167$). \\
\addlinespace[2pt]
\textbf{4. Tiering} & After 3 consecutive cross-cell feature matches (cosine distance $<0.02$) at $p'\neq p$, demote the entry to \emph{visible elsewhere}, restoring it on any miss. \\
\addlinespace[2pt]
\textbf{5. Eviction} & Cap high-priority entries at 3/cell (keep earliest + 2 newest) and low-priority globally at $\lfloor B/16\rfloor$ ($=32$). If $S>\lfloor B/4\rfloor$, evict low-priority first, then shortest pre-admission stability. \\
\addlinespace[2pt]
\textbf{6. Allocation} & Allocate the table up to $\lfloor B/4\rfloor$ slots and pack the densest feasible change-indexed log (up to 64 frames) into $B-S-1$ slots, dropping redundant tokens oldest-first when tight. \\
\addlinespace[2pt]
\textbf{7. Migration} & Track newly occluding patches via local pixel matching (with constant-velocity extrapolation through arm occlusion) and migrate the hidden entry from $p$ to the cover's new cell $p'$. \\
\bottomrule
\end{tabularx}
\end{table}

Each cell holds at most three high-priority entries, whereas low-priority (\emph{visible elsewhere}) entries share a separate global limit of $\lfloor B/16\rfloor$; consequently, a cell can temporarily hold more than three total entries when both priority tiers coexist (Appendix~\ref{app:impl}). Cover migration requires no object segmentation or class labels at inference. When a cup covers a block at $p$, the block's pre-change KV enters row $p$, tracks the covering cup patch locally as it slides to $p'$, and is invalidated on the check after the block reappears.

\subsection{Spatial-Address Readout Interface and Action-Only Training}
\label{sec:read}

Let $R(p)$ denote the active state-table entries addressed to base-camera cell $p$. To integrate cached KV entries into standard VLM self-attention without altering the flow-matching action expert, patch query $p$ at every layer $\ell \in \{1,\dots,18\}$ of the trainable VLM attends jointly over the standard multimodal prefix and row $R(p)$, with entries in other rows $p'\neq p$ masked out.

Because fine-tuning shifts VLM features relative to the frozen writer, each table entry $i \in R(p)$ at layer $\ell$ receives lightweight zero-initialized residual adapters and metadata embeddings,
\begin{align}
  \tilde{k}_i &= \mathrm{RoPE}_{p_i}\!\left(k_i + \Delta_K^{(\ell)} k_i\right), \label{eq:read_k} \\
  \tilde{v}_i &= v_i + \Delta_V^{(\ell)} v_i + e_a(a_i) + e_s(s_i), \label{eq:read_v}
\end{align}
where $\Delta_K^{(\ell)}$ and $\Delta_V^{(\ell)}$ are rank-16 factored linear projections with one factor initialized to zero, $e_a(a_i)$ embeds entry age (number of subsequent admissions at its cell, 16 bins), and $e_s(s_i)$ embeds management status (\emph{hidden}, \emph{hidden-after-migration}, or \emph{visible-elsewhere}). A zero-initialized per-layer scalar bias shifts table attention logits before the shared softmax, and two zero-initialized embeddings (16 and 32 bins) add the row-header grip count and first-interaction ordinal to patch $p$ before Layer~1. The adapters initially leave each stored key and value unchanged. Visible entries participate in attention from the first update.

\paragraph{Offline cache replay and action-loss training.}
Before training, we run the deterministic manager and frozen writer over the training demonstrations to precompute cached memory states, matching the online management rules during training without re-running the writer every epoch. Starting from pretrained $\pi_{0.5}$ weights with the vision tower frozen, we jointly optimize the VLM backbone, flow-matching action expert, event-log modulator, and readout adapters for 80,000 steps (batch size 64, base learning rate $10^{-4}$ selected on validation) using action loss alone, without auxiliary retrieval or KV-reconstruction losses. During online execution, the frozen writer encodes each checked frame once and changed cells update their references; Section~\ref{sec:system} and Appendix~\ref{app:budget} quantify the resulting server time and GPU memory overhead.

\section{Experiments}
\label{sec:exp}

\subsection{Experimental Setup}
\label{sec:setup}

\paragraph{Benchmark.}
We evaluate StateKV in simulation on RoboMME \citep{robomme}, a 7-DoF Franka tabletop manipulation benchmark in ManiSkill featuring a fixed base camera, a wrist camera, and 16 history-dependent tasks across four categories (Counting, Permanence, Reference, and Imitation; 100 demonstrations per task, 1,300-step execution limit).

\paragraph{Evaluation protocol and paired statistics.}
We selected the training recipe using RoboMME validation performance. Each reported StateKV test score uses the final checkpoint of a single 80,000-step training run without selecting intermediate checkpoints. Since each budget and ablation setting uses one training seed, confidence intervals reflect episode sampling uncertainty rather than retraining variance. For locally evaluated checkpoints on matched episodes, we compute within-task episode-paired differences and 95\% bootstrap confidence intervals using 2,000 resamples (20,000 resamples for the 12-task non-permanence summary). Evaluations spanned RTX PRO 5000 and A100 GPUs; every ablation in Table~\ref{tab:abl} is paired on the same GPU type, and cross-device checks of full 512-slot StateKV agreed on 356/400 (89.0\%) and 727/800 (90.9\%) validation episodes (Appendix~\ref{app:budget}).

\paragraph{Baselines.}
We compare against published RoboMME results \citep{robomme} and locally evaluated checkpoints on identical test episodes, including memory-free $\pi_{0.5}$ \citep{pi05}, MemoryVLA \citep{memoryvla}, MemER \citep{memer}, TokenDrop+Modul \citep{robomme}, FrameSamp+Modul \citep{robomme} (both published scores aggregated across three seeds and three final checkpoints per seed, and the released checkpoint re-evaluated locally), and training-free TempoFit \citep{tempofit} (local configuration: layers 6--11, window $C=8$, recency coefficient 1.0, retaining $\sim 4{,}600$ KV entries/layer and thus exceeding 512 slots).

\paragraph{Budget matching and overhead measurement.}
Our primary comparison matches the 512 active reader slots defined in Equation~\eqref{eq:budget} (with TempoFit exceeding this cap). Because StateKV table entries store 18-layer KV pairs (18\,KiB) whereas pooled log tokens store single-layer features (4\,KiB), we also compare active feature payloads at comparable byte budgets ($\le 1.9$\,MiB vs.\ 2\,MiB; $\le 3.75$\,MiB vs.\ 4\,MiB; Equation~\eqref{eq:bytes}). Server-side time per executed step and peak XLA VRAM are measured sequentially on a single A100 80\,GB GPU across the same 14 validation episodes (Appendix~\ref{app:budget}).

\subsection{Main Benchmark on RoboMME}
\label{sec:main_results}

\begin{table}[t]
\caption{Main benchmark results on RoboMME test episodes at 512 active slots ($16\times 50 = 800$ episodes, success rate in \%). Top block lists published scores aggregated by \citet{robomme} (FrameSamp+Modul averaged over 3 seeds $\times$ 3 final checkpoints); bottom block lists single-run local evaluations on identical test episodes. Bold marks the highest value in each column across all rows. TempoFit retains $\sim 4{,}600$ KV entries/layer across layers 6--11.}
\label{tab:main}
\centering\small
\begin{tabular*}{\linewidth}{@{\extracolsep{\fill}}lrrrrr@{}}
\toprule
Method & Counting & Permanence & Reference & Imitation & Mean \\
\midrule
$\pi_{0.5}$ (memory-free, \citealp{robomme}) & 28.8 & 17.0 & 17.2 & 8.8 & 17.9 \\
MemoryVLA \citep{memoryvla} & -- & -- & -- & -- & $<10$ \\
MemER \citep{memer} & 48.8 & 53.2 & 38.0 & 29.5 & 42.4 \\
TokenDrop+Modul \citep{robomme} & 52.3 & 26.8 & 34.7 & 38.3 & 38.0 \\
FrameSamp+Modul \citep{robomme} & 65.2 & 25.1 & 36.3 & 51.4 & 44.5 \\
\midrule
FrameSamp+Modul (local paired) & \textbf{70.0} & 24.5 & 36.0 & \textbf{51.5} & 45.5 \\
TempoFit (local, $>512$ slots) & 16.5 & 17.0 & 12.5 & 11.0 & 14.3 \\
\textbf{StateKV (Ours, 512 slots)} & 58.0 & \textbf{83.5} & \textbf{45.0} & 41.0 & \textbf{56.9} \\
\bottomrule
\end{tabular*}
\end{table}

Table~\ref{tab:main} summarizes test performance across all four RoboMME task categories. Published scores follow the aggregation in \citet{robomme}, while paired differences use our local evaluations on identical episodes. StateKV solved 455 of 800 test episodes (56.9\%), compared with 364/800 (45.5\%) for the locally paired FrameSamp+Modul checkpoint (+11.4 paired points, 95\% CI [7.9, 14.9]; on validation, 58.75\% vs.\ 44.75\%). Relative to published aggregates, StateKV is 12.4 points above FrameSamp+Modul (44.5\%) and 14.5 points above MemER (42.4\%). Under our local training-free configuration, TempoFit solved 114/800 episodes (14.3\%) despite retaining roughly an order of magnitude more KV entries per layer.

Performance varies strongly across task categories (Figure~\ref{fig:abl_tradeoff}b). Relative to local FrameSamp+Modul, StateKV gained +59.0 points [51.5, 66.0] on Permanence (83.5\% vs.\ 24.5\%) and +9.0 points [1.5, 16.5] on Reference (45.0\% vs.\ 36.0\%), while trailing by $-$12.0 points [$-$18.5, $-$5.5] on Counting (58.0\% vs.\ 70.0\%) and $-$10.5 points [$-$17.0, $-$4.5] on Imitation (41.0\% vs.\ 51.5\%). Section~\ref{sec:tasktype} analyzes this split and Appendix~\ref{app:additional} reports all 16 per-task counts.

\subsection{Temporal Perturbation Robustness and Mechanistic Probing}
\label{sec:mechanistic}

We next evaluate how StateKV responds to post-evidence temporal perturbations and revisit the Section~\ref{sec:analysis} diagnostic probes.

\begin{table}[t]
\caption{\textbf{(a)} Test success (\%) under post-evidence temporal perturbations across seven RoboMME tasks ($7\times 50 = 350$ episodes per column). \textbf{(b)} Revisiting the Section~\ref{sec:analysis} empirical diagnostics (validation episodes for object choice, delay sweep, and table masking; 800-episode test replay for attention ratios).}
\label{tab:time_mech}
\centering\small
\begin{tabular*}{\linewidth}{@{\extracolsep{\fill}}lrrrr@{}}
\toprule
(a) Method (7 test tasks, 350 eps/col) & None & Wait 300 & Slow $2\times$ & Wrist 100 \\
\midrule
$\pi_{0.5}$ (memory-free) & 24.0 & 23.1 & 22.3 & 23.1 \\
TokenDrop+Modul & 53.7 & 50.3 & 39.4 & 38.0 \\
FrameSamp+Modul & \textbf{64.0} & 22.6 & 41.7 & 27.7 \\
\textbf{StateKV (Ours)} & 62.0 & \textbf{65.7} & \textbf{43.1} & \textbf{42.0} \\
\bottomrule
\end{tabular*}

\vspace{0.6em}

\begin{tabular*}{\linewidth}{@{\extracolsep{\fill}}lcc@{}}
\toprule
(b) Diagnostic metric (units) & FrameSamp+Modul & \textbf{StateKV (Ours)} \\
\midrule
8-task object choice accuracy (val, \%) & 30.5 & \textbf{63.5} \\
Action-to-log evidence attention ratio (test slot median, $\times$) & \textbf{0.84} & 0.60 \\
Pure-evidence rows among evidence-bearing rows (test, \%) & -- & 73.7 \\
Evidence attention ratio in mixed table rows (test median, $\times$) & -- & 1.02 \\
Static delay sweep 0 / 300 / 700 steps (val, \%) & 65.7 / 20.6 / 20.9 & \textbf{65.4 / 63.4 / 61.1} \\
Change on masking state-table entries (3 val tasks, pts) & -- & $-$54.0 \\
\bottomrule
\end{tabular*}
\end{table}

\paragraph{Post-evidence temporal perturbations.}
Table~\ref{tab:time_mech}a tests three perturbations applied at the first action-chunk boundary satisfying task rules after decisive evidence appears across seven RoboMME test tasks (350 episodes per condition; Appendix~\ref{app:impl}), following temporal-perturbation testing in \citet{clock} with task-specific trigger timing. Without perturbation, FrameSamp+Modul solved 224/350 (64.0\%) versus 217/350 (62.0\%) for StateKV on this counting- and imitation-heavy subset. After the 300-step static wait, FrameSamp+Modul dropped by 41.4 points to 79/350 (22.6\%, near memory-free $\pi_{0.5}$ at 81/350 = 23.1\%), whereas StateKV solved 230/350 (65.7\%, paired change $+3.7$ points, 95\% CI [$-$0.6, +8.0]). StateKV recorded the highest observed success rate under all three perturbations. Continuous motion perturbations, namely halving execution speed over 600 steps (extending the horizon limit by 300 steps) or injecting 100 steps of wrist shaking, reduced StateKV accuracy by 18.9 and 20.0 points (compared with 22.3 and 36.3 points for FrameSamp+Modul, and 14.3 and 15.7 points for TokenDrop+Modul), leaving non-static motion jitter an open failure mode.

\paragraph{Revisiting the Section~\ref{sec:analysis} diagnostics.}
Table~\ref{tab:time_mech}b and Figure~\ref{fig:scaling}c summarize four follow-up probes. Validation object-choice accuracy across the eight permanence and reference tasks rose from 122/400 (30.5\%) to 254/400 (63.5\%). Extending static pauses on seven validation tasks to 700 steps yielded 65.4\%, 63.4\%, and 61.1\% at 0, 300, and 700 steps (versus 65.7\%, 20.6\%, and 20.9\% for FrameSamp+Modul; 700-step testing was run on validation only). Masking state-table entries at evaluation time while keeping row headers and the event log intact reduced success on VideoUnmask, ButtonUnmask, and PickHighlight from 116/150 (77.3\%) to 35/150 (23.3\%), a drop of 54.0 percentage points that indicates strong reliance on available table entries on those tasks.

Replaying all 800 test episodes with instrumentation reproduced every episode outcome identically (455/800). Across evidence slots, the median action-to-log attention ratio was $0.60\times$ $[0.59, 0.61]$ for StateKV (17,587 slots; 12\% $>1.0\times$) versus $0.84\times$ $[0.81, 0.87]$ for FrameSamp+Modul (10,439 slots; 35\% $>1.0\times$); averaging within events before taking the median gives $0.637\times$ versus $0.792\times$. Computing each head's median separately over events yielded 7/72 heads $>1.0\times$ for StateKV versus 0/72 for FrameSamp+Modul. Inside the state table, 2,979 of 4,043 evidence-bearing rows (73.7\%) contained only evidence entries, while on the remaining 1,064 mixed rows (26.3\%) attention remained nearly uniform ($1.02\times$ $[0.98, 1.04]$). Thus, most evidence-bearing table rows presented clean entries directly to the querying cell rather than relying on sharp within-row attention filtering.

\subsection{Ablation Study}
\label{sec:ablation}

\begin{figure}[t]
\centering
\includegraphics[width=\textwidth]{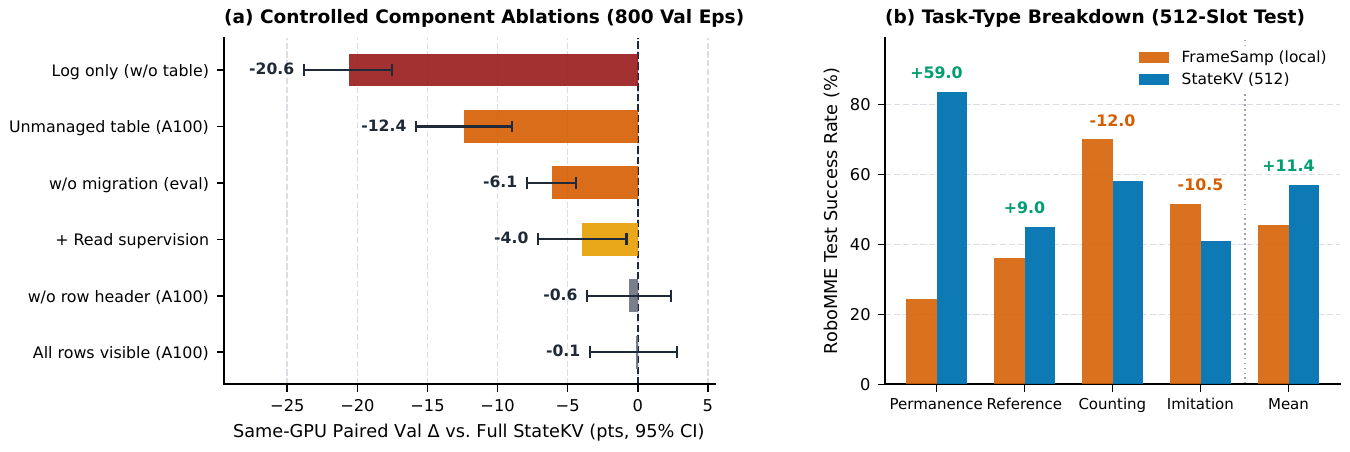}
\caption{\textbf{(a)} Controlled component ablations on RoboMME validation episodes (800 episodes each; error bars show 95\% same-GPU paired bootstrap CIs). Variants labeled (A100) are paired against Full StateKV on A100; remaining variants are paired on RTX PRO 5000. \textbf{(b)} RoboMME test breakdown across the four task categories at 512 active slots, contrasting local FrameSamp+Modul and StateKV.}
\label{fig:abl_tradeoff}
\end{figure}

To examine component contributions under the 512-slot budget, Table~\ref{tab:abl} and Figure~\ref{fig:abl_tradeoff}a report controlled variants trained for 80,000 steps and evaluated on RoboMME validation episodes (800 episodes each; full four-suite breakdowns in Appendix~\ref{app:additional}).

\begin{table}[t]
\caption{Controlled component ablations on RoboMME validation episodes at 512 active slots (800 episodes each). Rows marked (A100) are paired on A100 against Full StateKV (A100); remaining rows are paired on RTX PRO 5000 against Full StateKV (RTX PRO 5000). $\Delta$ reports same-GPU paired mean difference (percentage points) and 95\% CI.}
\label{tab:abl}
\centering\small
\begin{tabular*}{\linewidth}{@{\extracolsep{\fill}}lrrrr@{}}
\toprule
Setting & Mean & Perm. & Ref. & $\Delta$ vs.\ Full [95\% CI] \\
\midrule
\textbf{Full StateKV (RTX PRO 5000)} & \textbf{58.75} & 83.0 & 44.0 & -- \\
\textbf{Full StateKV (A100)} & 58.12 & 81.5 & 42.5 & -- \\
\midrule
\multicolumn{5}{@{}l}{\emph{Memory tier}} \\
Log only (w/o state table) & 38.12 & 18.5 & 35.0 & $-20.6$ $[-23.8,-17.5]$ \\
\midrule
\multicolumn{5}{@{}l}{\emph{Cache management}} \\
Unmanaged table (A100) & 45.75 & 51.5 & 38.0 & $-12.4$ $[-15.8,-9.0]$ \\
w/o migration (eval only) & 52.62 & 61.0 & 42.0 & $-6.1$ $[-7.9,-4.4]$ \\
\midrule
\multicolumn{5}{@{}l}{\emph{Readout \& training}} \\
$+$ Read supervision & 54.75 & 72.0 & 46.0 & $-4.0$ $[-7.1,-0.8]$ \\
w/o row header (A100) & 57.50 & 78.5 & 48.0 & $-0.6$ $[-3.6,+2.4]$ \\
All rows visible (A100) & 58.00 & 81.5 & 49.0 & $-0.1$ $[-3.4,+2.8]$ \\
\bottomrule
\end{tabular*}
\end{table}

\paragraph{State table, management, and migration.}
Because removing the state table, retraining with an unmanaged queue, and disabling migration at evaluation constitute distinct interventions (and the log-only model does not substitute an equal-byte alternative representation), their effects are not additive. Removing the state table (Log only) reduced validation accuracy by 20.6 points [$-$23.8, $-$17.5], dropping Permanence from 83.0\% to 18.5\% (versus 15.5\% for memory-free $\pi_{0.5}$). Replacing the seven-operation manager with an unmanaged queue (admitting every change including arm motion, disabling invalidation, tiering, and migration, and evicting FIFO) reduced validation accuracy by 12.4 points [$-$15.8, $-$9.0] relative to Full StateKV on A100, leaving overall accuracy close to FrameSamp+Modul (+1.0 [$-$2.8, +4.6] across devices). On the 14 remaining tasks outside the two cover-swap tasks, the unmanaged variant trailed full StateKV on A100 by 6.71 points [$-$10.14, $-$3.43]. Disabling cover migration at evaluation reduced net successes by 49 episodes ($-$6.1 points [$-$7.9, $-$4.4]; 59 pass-to-fail vs.\ 10 fail-to-pass episodes), with 44 of that net difference occurring on the two swap tasks (VideoUnmaskSwap $41\to 17$/50, ButtonUnmaskSwap $36\to 16$/50).

\paragraph{Readout constraints and training schedule.}
The action-only schedule scored 4.0 points [0.8, 7.1] higher than the two-stage schedule that adds a 5,000-step supervised reading warm-up and cosine feature-reconstruction loss (Appendix~\ref{app:training}; note that these two variants differ in both schedule and auxiliary loss). For both structural readout variants, the paired confidence intervals spanned zero: removing row headers shifted accuracy by $-$0.6 points [$-$3.6, +2.4], and relaxing the hard same-cell mask so every patch could attend to all active table rows shifted accuracy by $-$0.1 points [$-$3.4, +2.8]. Because the all-rows-visible variant still preserves per-entry spatial coordinates via $\mathrm{RoPE}_{p_i}$, spatial addressing remains active through rotary encoding even when the hard mask is relaxed.

\subsection{Task-Type Analysis}
\label{sec:tasktype}

Decomposing RoboMME test results by category (Figure~\ref{fig:abl_tradeoff}b and Appendix~\ref{app:additional}) shows that most of StateKV's gain comes from Permanence (+59.0 points, 167/200 vs.\ 49/200 for local FrameSamp+Modul across VideoUnmask, ButtonUnmask, and their Swap variants). On Reference, StateKV gained +18 net episodes overall (90/200 vs.\ 72/200), led by PickHighlight (+21 episodes, 30 vs.\ 9/50). On the other 12 non-permanence tasks combined, StateKV solved 288 of 600 episodes versus 315 for FrameSamp+Modul ($-$4.5 points, 95\% CI [$-$8.5, $-$0.5]), reflecting lower accuracy on Counting ($-$12.0 points, mainly StopCube 9 vs.\ 24/50 and PickXtimes 39 vs.\ 45/50) and Imitation ($-$10.5 points, mainly PatternLock 13 vs.\ 27/50 and RouteStick 30 vs.\ 35/50). Temporal compression from reserving up to 128 slots for the spatial state table and dropping similar log tokens may reduce temporal resolution on repeated motions and fine continuous trajectories, echoing the summary-versus-instance trade-off noted in streaming video memory \citep{protokv}.

\subsection{System Validation: Budget Scaling, Replay Rules, and Server Runtime}
\label{sec:system}

\begin{figure}[t]
\centering
\includegraphics[width=\textwidth]{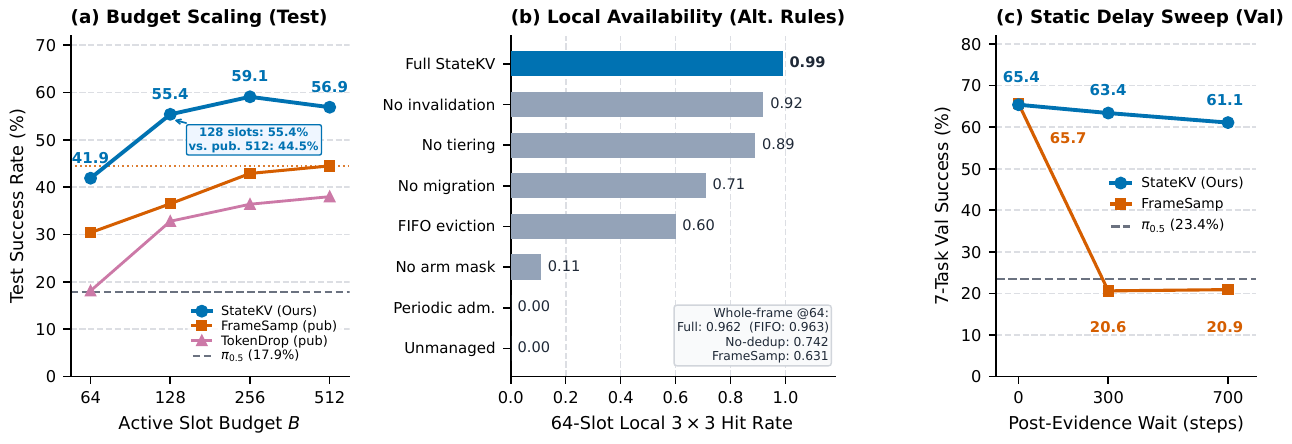}
\caption{System-level validation. \textbf{(a)} Slot-matched budget scaling on RoboMME test (800 episodes per point). StateKV exceeds published FrameSamp+Modul and TokenDrop+Modul at every budget and reaches 55.4\% at 128 slots versus 44.5\% published for 512-slot FrameSamp+Modul. \textbf{(b)} Categorical comparison of 64-slot local $3\times 3$ permanence hit rates across alternative management rules replayed on 800 validation trajectories (frame-by-frame migration applies to the two swap tasks); inset summarizes 64-slot whole-frame recoverability. \textbf{(c)} Post-evidence static delay sweep across seven validation tasks (350 episodes per point).}
\label{fig:scaling}
\end{figure}

\paragraph{Slot-matched and comparable-byte budget sensitivity.}
Figure~\ref{fig:scaling}a shows RoboMME test accuracy across active budgets $B \in \{64, 128, 256, 512\}$ (each trained once for 80,000 steps). StateKV achieved 41.9\%, 55.4\%, 59.1\%, and 56.9\% (335, 443, 473, and 455 of 800), exceeding published FrameSamp+Modul (30.4\%, 36.5\%, 42.9\%, 44.5\%) and TokenDrop+Modul (18.1\%, 32.8\%, 36.4\%, 38.0\%) at every budget, and reaching 55.4\% at 128 slots versus 44.5\% published for 512-slot FrameSamp+Modul. Because 64--256 slots ran on A100 and 512 slots on RTX PRO 5000 with one seed each, 59.1\% versus 56.9\% does not establish an interior optimum. Comparing active feature payloads at comparable byte budgets (Equation~\eqref{eq:bytes}) gives the same ordering: at $\le 1.9$\,MiB (256 slots) StateKV scored 59.1\% versus 44.5\% for 2\,MiB FrameSamp (512 slots), and at $\le 3.75$\,MiB (512 slots) it scored 56.9\% versus 45.9\% for 4\,MiB FrameSamp (1,024 slots). In Appendix~\ref{app:additional} (Table~\ref{tab:six_budgets}), scaling to a 1,024-slot active budget (retaining the 64-frame log cap) reached 60.88\% (487/800 vs.\ 45.87\% published FrameSamp), while a relaxed-budget run with a 600-frame log buffer solved 427/800 (53.38\%).

\paragraph{Fixed-trajectory replay under alternative rules.}
We replayed 800 fixed validation trajectories of FrameSamp+Modul under alternative management rules without retraining (Figure~\ref{fig:scaling}b; full breakdown in Table~\ref{tab:replay_full}, Appendix~\ref{app:impl}). Because disabling certain components alters multiple downstream stages (for example, periodic admission also changes invalidation, tiering, and eviction, and FIFO alters tiering) and frame-by-frame migration input was available only for the two swap tasks, these comparisons measure offline storage availability rather than an additive closed-loop causal chain. On whole-frame evidence recoverability at 64 slots, StateKV scored 0.962 (and FIFO scored 0.963) versus 0.742 without log deduplication, 0.631 for uniform FrameSamp, and 0.366 for TokenDrop (at 512 slots, 0.998 vs.\ 0.988, 0.983, and 0.756). On 64-slot local $3\times 3$ permanence hit rate across the four permanence tasks, full StateKV scored 0.99, compared with 0.92 without invalidation, 0.89 without tiering, 0.71 without migration, 0.60 with FIFO eviction, 0.11 without arm masking, and 0.00 for periodic admission or an unmanaged table (even though the unmanaged table retained 0.943 whole-frame recoverability).

\paragraph{Server runtime and peak VRAM.}
On a single A100 80\,GB GPU across 14 validation episodes (excluding the first call and its 16 steps for timing; peak VRAM includes initialization and co-resident writer weights; Table~\ref{tab:cost} in Appendix~\ref{app:budget}), server time averaged 73.2\,ms per executed step with 25.8\,GiB peak XLA VRAM for 512-slot StateKV, compared with 21.7\,ms/step and 8.2\,GiB for FrameSamp+Modul ($3.38\times$ server time), 16.8\,ms/step and 6.5\,GiB for TempoFit, and 13.1\,ms/step and 6.4\,GiB for memory-free $\pi_{0.5}$. Decomposing StateKV's 73.2\,ms/step yields 22.3\,ms for policy forward (excluding writing and management, which are not comparable to FrameSamp's total 21.7\,ms server time), 40.2\,ms (54.9\%) for writing (34.2\,ms frozen-writer prefix pass plus 6.0\,ms frame buffering), and 10.8\,ms for cache management. Sharing prefix computation with the policy backbone or running writer updates asynchronously is a natural direction to reduce this server overhead, though its net effect remains to be tested.

\section{Related Work}
\label{sec:related}

\paragraph{Memory-augmented Vision-Language-Action policies.}
Single-frame VLA policies such as the memory-free $\pi_{0.5}$ configuration \citep{pi05} rely solely on instantaneous observations and struggle when cues vanish before action execution. Recent work adds memory along three directions. First, perceptual history baselines in RoboMME \citep{robomme}, including FrameSamp+Modul and TokenDrop+Modul, pass sampled frame tokens to an action-expert modulator, while TempoFit \citep{tempofit}, StreamPI \citep{streampi}, and DySta \citep{dysta} reuse or prune multi-frame VLM KV states across steps (for example, StreamPI incorporates instruction anchoring and random interval training); on uniform frame-sampling baselines, wall-clock indexing remains sensitive to static-delay dilution and temporal shortcuts \citep{clock}. Second, external or hierarchical memory systems such as MemoryVLA \citep{memoryvla}, MemER \citep{memer}, SAM2Act \citep{sam2act}, and HiMe \citep{hime} maintain perceptual-cognitive feature banks, retrieved historical observations, segmentation-based spatial memories, or hierarchical planners outside single-pass self-attention. Third, SOMA \citep{soma} aggregates multi-view scans from a movable head camera for out-of-vision manipulation. StateKV complements these approaches by storing occluded patch appearances inside the VLM's native layer-wise KV space (paired with a pooled-feature event log read through the modulator) under a bounded active slot budget governed by physical re-observability.

\paragraph{Streaming visual KV memory and structured world models.}
Managing bounded visual context over continuous streams is closely studied in streaming video understanding and video world models. ProtoKV \citep{protokv} summarizes evicted visual tokens into a fixed-capacity prototype bank to handle delayed queries under post-evidence update pressure, and Decouple and Cache \citep{decouplecache} separates KV construction from positional encoding to support re-indexing over long streams. In autoregressive video generation and world modeling, Context Forcing \citep{contextforcing} combines slow change-triggered memory with fast local context, Flow Equivariant World Models \citep{floweqwm} transform structured memory equivariantly with motion, and WorldTrace \citep{worldtrace} and L2M \citep{l2m} maintain addressable or dynamically managed context slots. StateKV adapts spatially re-indexed visual KV management to tabletop manipulation, using physical occlusion, cover translation, and reappearance to govern cache updates.

\paragraph{KV cache compression and eviction in large language models.}
LLM inference research studies bounded KV caching to curb attention and memory costs. Retrospective pruning methods evict tokens using past attention statistics or fixed windows, whereas QUEST \citep{quest} selects KV cache pages dynamically using the current query. More recent methods train eviction policies or compression schedules for downstream utility, including Learning to Evict from Key-Value Cache (KVP, \citealp{kvp}), Make Each Token Count \citep{count}, and inference-time compression scaling in DMS \citep{dms}, while LongMem \citep{longmem} decouples a frozen memory encoder from a trainable reader. Rather than predicting abstract textual relevance, StateKV grounds cache admission, migration, and invalidation in tabletop visibility geometry.

\section{Conclusion and Limitations}
\label{sec:conclusion}

We analyzed why bounded uniform frame sampling fails on history-dependent tabletop manipulation and introduced StateKV, a visibility-aware KV cache manager driven by physical re-observability. Within a 512-slot active reader budget, StateKV combines a spatially addressed pre-RoPE native-KV state table with a change-triggered event log, updated by seven deterministic operations and trained end-to-end on action loss alone. Across RoboMME test episodes, 512-slot StateKV solved 455 of 800 episodes (56.9\%) versus 364 (45.5\%) for the locally paired FrameSamp+Modul checkpoint (+11.4 points), reached 55.4\% with 128 active slots (versus 44.5\% published for 512-slot FrameSamp+Modul), and held 65.7\% accuracy under 300-step static waits where FrameSamp+Modul fell to 22.6\%. The largest gains occurred when a previously visible target was hidden or moved.

\paragraph{Limitations.}
We evaluated a fixed-camera system on RoboMME in simulation with one training seed per configuration. Gains were largest on object permanence and visual reference, while repeated-motion counting, trajectory imitation, and continuous motion perturbations ($2\times$ slowdown and wrist shaking) remained challenging. Spatial indexing and 2D local cover migration rely on a static base camera and would require 3D or pose-conditioned addressing to handle mobile viewpoints or non-rigid rearrangements. Maintaining a separate frozen writer increased server time ($3.38\times$ FrameSamp+Modul, 73.2 vs.\ 21.7\,ms/step) and peak XLA memory (25.8\,GiB on A100). Physical-robot deployment is left for future work.

\bibliographystyle{plainnat}
\bibliography{refs}

\clearpage
\appendix
\section{Implementation and Evaluation Details}
\label{app:impl}

\paragraph{Visual matching thresholds.}
Base-camera RGB images are resized to $224\times 224$ and partitioned into a $16\times 16$ grid of $14\times 14$ patches. Same-cell change detection computes mean absolute RGB difference on $[-1,1]$, triggering an update at $\ge 0.167$ (exact threshold $0.16704393334587606$) and reappearance invalidation below the same threshold. Cross-cell matching compares patch visual features across unmasked cells $p'\neq p$ and flags a match when cosine distance falls below $0.02$. The event log maintains its own unmasked reference (including the robot arm) and marks a pooled token redundant when all 16 patches in its $4\times 4$ block have mean absolute RGB difference $<0.08$ relative to the next sampled frame (or the live frame for the newest sample).

\paragraph{Six-stage execution order and capacity bounds.}
At every fourth environment frame, the manager executes six ordered stages: (1)~propagate active cover tracks via local pixel matching (using constant-velocity extrapolation when the cover passes behind the arm mask), (2)~invalidate any table entry whose stored appearance reappears at its current cell $p$, (3)~admit prior references that remained stable for $\ge 2$ consecutive visible (unmasked) checks before changing, (4)~update \emph{visible-elsewhere} tiering (3 consecutive cross-cell matches at cosine distance $<0.02$ demote an entry to low priority, while any miss restores it to high priority), (5)~enforce per-cell and global capacity limits, and (6)~allocate the remaining $B-S-1$ active slots to the event log. Newly admitted high-priority entries initialize cover tracking, and demotion or eviction terminates tracking. Within each cell, if high-priority entries exceed 3, the manager keeps the earliest entry and the two most recent. Low-priority entries obey a separate global cap of $\lfloor B/16\rfloor$ ($=32$ at $B=512$); because low-priority records can coexist alongside high-priority records in the same cell, observed total per-cell maxima at $B=512$ reached 8 on training demonstrations and 7 on validation demonstrations. When total active entries $S > \lfloor B/4\rfloor$, low-priority entries with the longest consecutive elsewhere-match streaks are evicted first, followed by high-priority entries with the shortest pre-admission stability duration.

\paragraph{Event-log packing.}
For bounded budgets $B \le 512$ and the 1,024-slot run, candidate sample counts sweep from $\min(32, \lfloor B/16\rfloor)$ up to a 64-frame cap uniformly spaced in change-counter space (discarding duplicate indices); the relaxed-budget run expands this log buffer cap to 600 frames. The manager selects the largest distinct frame set whose retained tokens fit within $B-S-1$ active slots (keeping redundant tokens when space allows); if none fits, it starts from $\min(32, \lfloor B/16\rfloor)$ frames and drops redundant tokens oldest-first, followed by earliest non-redundant tokens if still over budget. Static tensors allocate padded buffers with inactive entries masked out, and Equation~\eqref{eq:budget} counts only unmasked active slots exposed to the reader.

\paragraph{Readout adapters and embeddings.}
At each of the 18 VLM layers, $\Delta_K^{(\ell)}$ and $\Delta_V^{(\ell)}$ are factored into two linear maps of inner rank 16, with one factor initialized to zero and the other randomly. Entry age embedding $e_a$ uses 16 bins; status embedding $e_s$ encodes three states (\emph{hidden}, \emph{hidden-after-migration}, \emph{visible-elsewhere}); row-header embeddings use 16 bins for gripper transition counts and 32 bins for episode-wide first-interaction ordinal rank.

\paragraph{Fixed-trajectory replay metrics.}
Across 800 validation trajectories of FrameSamp+Modul, we compute two decoupled storage metrics. First, \emph{whole-frame recoverability} (averaged equally across all 16 tasks) is a composite proxy checking whether an evidence frame is recoverable from the 16-block event log (direct token or unchanged successor, with the live frame supplying unchanged background only) or covered by a state-table entry whose source frame falls within the evidence window and in which the target occupies at least $1/4$ of the source patch, or directly visible at decision time. For TokenDrop (64 blocks per compared frame), replay evaluates its frame-selection rule with one-frame offset (frames $8, 16, \dots$ vs.\ $7, 15, \dots$ in official evaluation). Second, \emph{local permanence hit rate} (averaged equally across the four permanence tasks; denominators 52, 52, 59, and 60 decisions) checks whether a hidden block covering at least $1/16$ of its source patch has a stored pre-change table entry within a $3\times 3$ cell neighborhood of its simulator-projected location at decision time. Frame-by-frame migration inputs were available only for VideoUnmaskSwap and ButtonUnmaskSwap during offline replay.

\paragraph{Temporal perturbation specifications.}
All perturbations in Table~\ref{tab:time_mech} are evaluated on seven tasks (PickXtimes, SwingXtimes, MoveCube, RouteStick, PatternLock, BinFill, PickHighlight), triggered at the first action-chunk boundary satisfying task rules after decisive evidence appears. Static wait holds robot actions constant for 300 or 700 steps (extending the episode limit by 300 or 700 steps). Slowdown ($2\times$) interpolates 300 steps of actions across a 600-step window (extending the episode limit by 300 steps). Wrist shake adds $0.3\sin(2\pi t/23)$ to joint~7 for 92 steps followed by an 8-step hold (extending the limit by 100 steps).

\paragraph{Training and checkpoint selection.}
Every RoboMME model (four main budgets, five ablations, and two extended appendix capacities) was trained for 80,000 steps (batch size 64, base learning rate $10^{-4}$; the two-stage read-supervision ablation used 5,000 warm-up steps followed by 75,000 joint steps) and evaluated at its final checkpoint without intermediate checkpoint selection.

\section{Memory Footprint, Server Overhead, and Device Parity}
\label{app:budget}

\paragraph{Active feature payload versus deployment memory.}
In bfloat16, each state-table entry stores $18\times 2\times 256$ scalars ($18$\,KiB), each pooled event-log token stores $2{,}048$ scalars ($4$\,KiB), and all 256 two-byte row headers take $512$\,B ($<1$\,KiB). Under $S+L+1 \le B$ and $S \le \lfloor B/4\rfloor$, we have $L \le B-1-S$ (so $L \le 383$ at maximum $S=128$ when $B=512$, and $L \le 191$ at maximum $S=64$ when $B=256$; smaller $S$ allows larger $L$). The active reader payload therefore satisfies $18S + 4L + 1 \le 4B - 3 + 14\lfloor B/4\rfloor$\,KiB, yielding $3{,}837$\,KiB ($\le 3.75$\,MiB) at $B=512$ and $1{,}917$\,KiB ($\le 1.9$\,MiB) at $B=256$. These bounds cover only active feature inputs exposed to the reader and exclude index metadata, attention masks, manager history retained for log selection, model weights, and transient buffers. Local TempoFit \citep{tempofit} retains eight recent prefixes across layers 6--11 ($\sim 4{,}600$ tokens/layer $\times 6$ layers $\times 1$\,KiB $\approx 27$\,MiB, inserting demonstration frames every 16 steps with recency coefficient 1.0).

\begin{table}[ht]
\caption{Server-side time per executed step and peak XLA VRAM measured sequentially on a single A100 80\,GB GPU across the same 14 validation episodes (seed 7, first two episodes of each Table~\ref{tab:time_mech} task). Timing excludes the initial server call and its 16 executed steps, dividing remaining server time by remaining executed steps and averaging equally across 14 episodes. Peak GiB includes initialization and co-resident frozen-writer weights for StateKV.}
\label{tab:cost}
\centering\small
\begin{tabular*}{\linewidth}{@{\extracolsep{\fill}}llrrr@{}}
\toprule
Method & Active slots & Active payload (bf16) & ms / step & Peak GiB \\
\midrule
$\pi_{0.5}$ (memory-free) & 0 & 0 & 13.1 & 6.4 \\
FrameSamp+Modul & 512 & 2\,MiB & 21.7 & 8.2 \\
TempoFit (local) & $\sim$4,600/layer (L6--11) & $\sim$27\,MiB & 16.8 & 6.5 \\
\textbf{StateKV (Ours)} & 512 & $\le$3.75\,MiB & 73.2 & 25.8 \\
\bottomrule
\end{tabular*}
\end{table}

\paragraph{Latency decomposition.}
StateKV server time averaged $3.38\times$ FrameSamp+Modul (Table~\ref{tab:cost}), comprising 22.3\,ms for policy forward (excluding write and manager calls), 40.2\,ms (54.9\%) for writing (34.2\,ms frozen-writer prefix pass plus 6.0\,ms frame buffering), and 10.8\,ms for cache management (sub-components rounded independently, summing to 73.3\,ms vs.\ unrounded total 73.2\,ms). Baselines ran with XLA preallocation fraction 0.400 and StateKV with 0.366; all episodes including occasional slow calls were retained.

\paragraph{Cross-GPU evaluation parity.}
Before running smaller budgets and ablations on A100 GPUs, we compared full 512-slot StateKV across A100 and RTX PRO 5000 on the first 25 validation episodes per task (400 episodes): outcomes agreed on 356/400 (89.0\%, paired difference $-1.50$ points $[-4.75, +1.75]$). Across all 800 validation episodes in Table~\ref{tab:abl}, outcomes agreed on 727/800 (90.9\%, 58.12\% vs.\ 58.75\%). To control for hardware differences, all ablation deltas in Table~\ref{tab:abl} are paired on the same GPU type.

\section{Extended Budgets, Replay Tables, and Per-Task Breakdowns}
\label{app:additional}

\begin{table}[ht]
\caption{Complete RoboMME test accuracy (\%) across six capacity regimes (800 episodes each, one seed per run). Both the 1,024-slot run (64-frame log buffer) and the relaxed-budget run (600-frame log buffer; at most 523 checks observed on this test set) trained for 80,000 steps and were evaluated once on A100.}
\label{tab:six_budgets}
\centering\small
\begin{tabular*}{\linewidth}{@{\extracolsep{\fill}}lrrrrrr@{}}
\toprule
RoboMME Test & 64 & 128 & 256 & 512 & 1,024 & Relaxed budget \\
\midrule
StateKV successes / 800 & 335 & 443 & 473 & 455 & 487 & 427 \\
\textbf{StateKV mean success (\%)} & \textbf{41.88} & \textbf{55.38} & \textbf{59.12} & \textbf{56.88} & \textbf{60.88} & \textbf{53.38} \\
\quad Counting (\%) & 51.0 & 52.5 & 56.5 & 58.0 & 57.0 & 54.0 \\
\quad Permanence (\%) & 46.5 & 92.0 & 92.0 & 83.5 & 92.5 & 77.5 \\
\quad Reference (\%) & 33.5 & 41.0 & 48.0 & 45.0 & 50.0 & 43.5 \\
\quad Imitation (\%) & 36.5 & 36.0 & 40.0 & 41.0 & 44.0 & 38.5 \\
\midrule
Official FrameSamp (published, \%) & 30.42 & 36.54 & 42.90 & 44.51 & 45.87 & -- \\
\bottomrule
\end{tabular*}
\end{table}

\paragraph{Extended capacities (Table~\ref{tab:six_budgets}).}
Scaling the active slot budget to 1,024 reached 60.88\% (487/800, 15.0 points above published 1,024-slot FrameSamp at 45.87\%). The relaxed-budget run used a 600-frame log buffer (requiring at most 523 checks on this test set, while retaining management thresholds and implementation caps) and solved 427/800 episodes (53.38\%, 60 fewer than 1,024 slots).

\paragraph{Per-task paired test outcomes at 512 slots.}
Success counts out of 50 episodes (local FrameSamp+Modul / StateKV) are:
\emph{Counting}: BinFill 23/23, PickXtimes 45/39, SwingXtimes 48/45, StopCube 24/9 ($\Delta=-12.0$ $[-18.5,-5.5]$).
\emph{Permanence}: VideoUnmask 17/42, VideoUnmaskSwap 13/40, ButtonUnmask 10/45, ButtonUnmaskSwap 9/40 ($\Delta=+59.0$ $[+51.5,+66.0]$).
\emph{Reference}: PickHighlight 9/30, VideoRepick 16/15, VideoPlaceButton 26/30, VideoPlaceOrder 21/15 ($\Delta=+9.0$ $[+1.5,+16.5]$).
\emph{Imitation}: MoveCube 39/37, InsertPeg 2/2, PatternLock 27/13, RouteStick 35/30 ($\Delta=-10.5$ $[-17.0,-4.5]$).
Across the 12 non-permanence tasks combined (600 episodes), StateKV solved 288 versus 315 for FrameSamp+Modul ($\Delta=-4.5$, 95\% CI $[-8.5,-0.5]$ at 20,000 resamples; $[-8.50,-0.17]$ at 2,000 resamples).

\begin{table}[ht]
\caption{Full four-suite RoboMME validation breakdown for Table~\ref{tab:abl} (800 episodes each, \%). Same-GPU paired $\Delta$ uses Full StateKV on RTX PRO 5000 or A100 as marked; secondary cross-GPU deltas against RTX PRO 5000 for the three A100 variants are $-13.00$ $[-16.25,-9.75]$ (Unmanaged), $-1.25$ $[-4.38,+2.00]$ (w/o row header), and $-0.75$ $[-4.00,+2.38]$ (All rows visible). On the 14 non-swap tasks, Unmanaged trailed Full StateKV (A100) by $-6.71$ $[-10.14,-3.43]$.}
\label{tab:abl_full}
\centering\small
\begin{tabular*}{\linewidth}{@{\extracolsep{\fill}}lrrrrrr@{}}
\toprule
Variant & Count. & Perm. & Ref. & Imit. & Mean & Same-GPU $\Delta$ [95\% CI] \\
\midrule
\textbf{Full StateKV (RTX PRO 5000)} & 60.0 & 83.0 & 44.0 & 48.0 & 58.75 & -- \\
\textbf{Full StateKV (A100)} & 60.5 & 81.5 & 42.5 & 48.0 & 58.12 & -- \\
Log only (w/o state table) & 50.5 & 18.5 & 35.0 & 48.5 & 38.12 & $-20.62$ $[-23.75,-17.50]$ \\
Unmanaged table (A100) & 53.5 & 51.5 & 38.0 & 40.0 & 45.75 & $-12.38$ $[-15.75,-9.00]$ \\
w/o migration (eval only) & 60.0 & 61.0 & 42.0 & 47.5 & 52.62 & $-6.12$ $[-7.88,-4.38]$ \\
$+$ Read supervision & 57.5 & 72.0 & 46.0 & 43.5 & 54.75 & $-4.00$ $[-7.12,-0.75]$ \\
w/o row header (A100) & 60.0 & 78.5 & 48.0 & 43.5 & 57.50 & $-0.62$ $[-3.62,+2.38]$ \\
All rows visible (A100) & 56.5 & 81.5 & 49.0 & 45.0 & 58.00 & $-0.12$ $[-3.38,+2.75]$ \\
\bottomrule
\end{tabular*}
\end{table}

\begin{table}[ht]
\caption{Fixed-trajectory replay across 800 validation trajectories (backing Figure~\ref{fig:scaling}b). Left columns show whole-frame recoverability across 64--512 slots (equal average over 16 tasks); right columns show 64-slot local $3\times 3$ hit rate on the four permanence tasks (VU/BU/VUS/BUS = Video/Button Unmask [Swap], equal average over 4 tasks). Bold highlights the full StateKV row name only (note FIFO achieves 0.963 vs.\ 0.962 at 64 slots on whole-frame recoverability).}
\label{tab:replay_full}
\centering\small
\setlength{\tabcolsep}{4.0pt}
\begin{tabular*}{\linewidth}{@{\extracolsep{\fill}}lrrrr|rrrrr@{}}
\toprule
Management rule & 64 & 128 & 256 & 512 & VU & BU & VUS & BUS & Mean \\
\midrule
\textbf{Full StateKV manager} & 0.962 & 0.988 & 0.997 & 0.998 & 1.00 & 1.00 & 0.98 & 0.98 & 0.99 \\
No invalidation & 0.956 & 0.987 & 0.997 & 0.998 & 1.00 & 1.00 & 0.85 & 0.85 & 0.92 \\
No tiering & 0.962 & 0.988 & 0.997 & 0.998 & 1.00 & 1.00 & 0.76 & 0.80 & 0.89 \\
No migration & 0.962 & 0.988 & 0.997 & 0.998 & 1.00 & 1.00 & 0.37 & 0.47 & 0.71 \\
FIFO eviction & 0.963 & 0.988 & 0.997 & 0.998 & 1.00 & 1.00 & 0.14 & 0.25 & 0.60 \\
No arm mask & 0.946 & 0.977 & 0.994 & 0.998 & 0.17 & 0.13 & 0.10 & 0.02 & 0.11 \\
Periodic admission & 0.942 & 0.977 & 0.994 & 0.998 & 0.00 & 0.00 & 0.00 & 0.00 & 0.00 \\
Log without deduplication & 0.742 & 0.898 & 0.964 & 0.988 & -- & -- & -- & -- & -- \\
Unmanaged table & 0.943 & 0.977 & 0.994 & 0.998 & 0.00 & 0.00 & 0.00 & 0.00 & 0.00 \\
FrameSamp (uniform) & 0.631 & 0.856 & 0.962 & 0.983 & -- & -- & -- & -- & -- \\
TokenDrop (change patches) & 0.366 & 0.374 & 0.498 & 0.756 & -- & -- & -- & -- & -- \\
\bottomrule
\end{tabular*}
\end{table}

\section{Training Schedule Selection}
\label{app:training}

Initial validation exploration on an earlier manager compared three 80,000-step training schedules on RoboMME validation, yielding 298/800 (37.25\%) for two-stage read-then-joint training, 206/800 (25.75\%) for staged event-log introduction, and 214/800 (26.75\%) for continuing from a memory-free checkpoint. After finalizing the seven-operation manager, an early learning-rate comparison at 20,000 joint steps raised validation accuracy from 34.75\% at $5\times 10^{-5}$ to 39.00\% at $10^{-4}$ ($+4.25$ $[+0.88, +7.38]$), while $2\times 10^{-4}$ reached 40.25\% ($+1.25$ $[-1.88, +4.62]$ vs.\ $10^{-4}$). At the end of the 75,000-step joint stage (after the 5,000-step read warm-up with 0.1 auxiliary cosine-reconstruction weight), the $10^{-4}$ two-stage model reached 438/800 (54.75\%) versus 373/800 (46.62\%) at $5\times 10^{-5}$ ($+8.12$ $[+4.88, +11.50]$). Finally, removing the 5,000-step reading warm-up and auxiliary loss to train end-to-end for 80,000 steps purely on action loss raised validation accuracy from 438/800 (54.75\%) to 470/800 (58.75\%, $+4.00$ $[+0.75, +7.12]$), which we adopted for test evaluation.

\end{document}